\documentclass[10pt,twocolumn,letterpaper]{article}

\usepackage[pagenumbers]{iccv}

\usepackage{bm}
\usepackage{nicefrac}
\usepackage{microtype}
\usepackage{algorithm}
\usepackage{algorithmic}

\definecolor{iccvblue}{rgb}{0.21,0.49,0.74}
\usepackage[pagebackref,breaklinks,colorlinks,allcolors=iccvblue]{hyperref}
\hypersetup{pdftitle={TailKeep: Query-Agnostic Visual KV-Cache Compression via Spectral-Tail Selection},pdfauthor={George Pavlidis, Vasileios Arampatzakis, Vasileios Sevetlidis},pdfsubject={},pdfkeywords={},pdfcreator={}}

\def\paperID{*****}
\def\confName{ICCV}
\def\confYear{2027}

\title{TailKeep: Query-Agnostic Visual KV-Cache Compression\\via Spectral-Tail Selection}

\author{George Pavlidis\\
Athena Research Center\\
Xanthi, Greece\\
{\tt\small gpavlid@athenarc.gr}
\and
Vasileios Arampatzakis\\
Athena Research Center\\
Xanthi, Greece\\
{\tt\small vasilis.arampatzakis@athenarc.gr}
\and
Vasileios Sevetlidis\\
Athena Research Center\\
Xanthi, Greece\\
{\tt\small vasiseve@athenarc.gr}
}

\begin{document}
\maketitle

%======================================================================
% ABSTRACT
%======================================================================
\begin{abstract}
Vision-language models encode a document page into thousands of visual tokens, whose keys and values are stored in the KV cache and attended to at every generation step. When several questions are asked about the same page, this cache has to be compressed once, before any question is known. We present TailKeep, a training-free, query-agnostic method that decides which visual tokens to keep from the cached Value vectors alone. TailKeep weights each token by its Value energy across layers and heads, and then greedily keeps the tokens whose last-layer Value descriptors add new directions, through a ridge-regularized log-determinant diversity objective. This objective is a concave function of the spectral energies of the selected descriptors, so it rewards energy added along weakly covered directions, without computing a decomposition. A block-wise Metal kernel performs the selection in 41 to 125 ms per page. On a held-out set of 100 DocVQA pages and 583 questions with Qwen2.5-VL-7B, evaluated under an analysis plan fixed in advance, TailKeep improves exact match over end-of-image attention by 8.75 and 12.35 percentage points at 75\% and 85\% visual-token eviction, that is, keeping 25\% and 15\% of the visual tokens, while the difference at 50\% is not significant. It also outperforms an energy baseline and an image-only SnapKV-style adaptation at all three budgets. Development experiments associate these gains with retaining more of the Value spectrum. Code is available at \url{https://github.com/gpavlid/TailKeep}.
\end{abstract}

%======================================================================
% 1. INTRODUCTION
%======================================================================
\begin{figure*}[t]
\centering
\includegraphics[width=\textwidth]{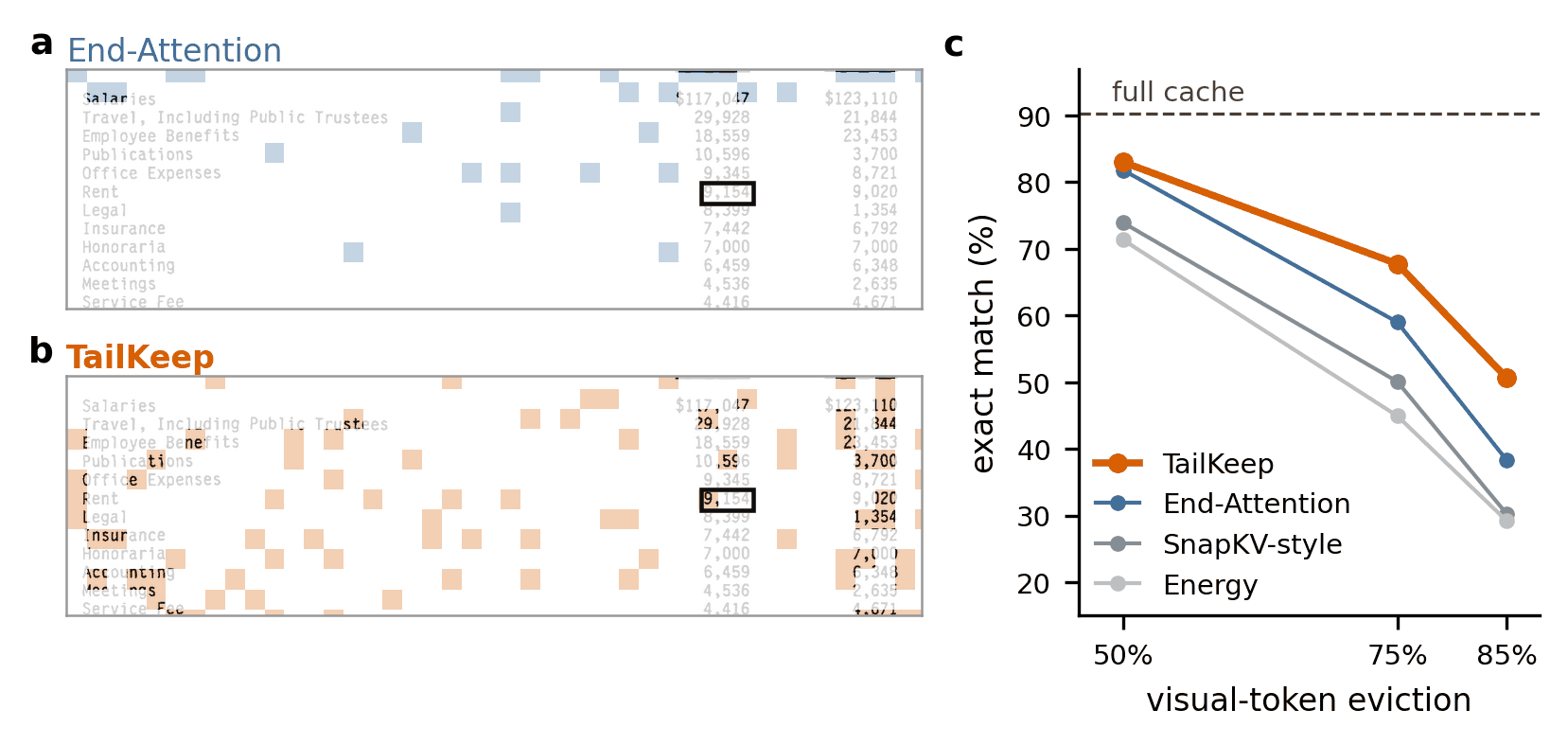}
\caption{Tokens kept at 85\% eviction (a, b) and exact match against eviction ratio (c).}
\label{fig1}
\end{figure*}

\section{Introduction}
\label{sec:intro}

Vision-language models (VLMs) now read documents well enough to answer detailed questions about forms, invoices and reports \citep{bai2025qwen25vl, mathew2021docvqa}. To do so, they turn a single high-resolution page into thousands of visual tokens, and during generation they keep the key and value vectors of every token in memory, in what is called the key-value (KV) cache. For a dense page this cache is large. In the float32 setup we evaluate, the visual keys and values take 112 KiB per visual token, about 326 MiB for an average page. This storage is repeated for every page whose cache is kept for later questions, and every generated token attends over the whole visual prefix. The cost is most visible in a common way of working with documents, where a user uploads a page once and then asks a series of questions about it. The image is encoded a single time, in the prefill stage, and the same cache is reused for every question. If the cache is to be compressed, this has to happen \emph{before any question is known}, so the compression must be query-agnostic. Most KV-cache compression methods were not designed for this setting. They keep the tokens that receive the most attention from the current prompt or from a short window of recent tokens \citep{zhang2023h2o, li2024snapkv, tu2025vlcache}. Without a question, that attention comes only from the image itself, and attention in transformers is known to concentrate on a few tokens, the so-called attention sinks \citep{xiao2024streamingllm}. On a dense page, the budget can then go to a few structural tokens, while the small patches that hold a number, a date or a code are dropped. Keeping the tokens with the strongest features instead tends to fail in a different way, because large headers and bold strokes produce many similar strong tokens that fill the budget with redundant content.

\autoref{fig1} illustrates the problem on a crop of a page of financial statements (DocVQA document ffjw0228\_11). TailKeep and End-Attention, the strongest of our baselines, keep the same 15\% of the visual tokens (85\% eviction), chosen before any question is seen, and in panels (a) and (b) the kept tokens are tinted while the evicted ones are faded. End-Attention, which keeps the tokens that the end-of-image token (the special token that closes the image in the model's input) attends to, keeps very few tokens on the rows of the expense table, while TailKeep spreads the same budget over the rows and over the numbers in both year columns. The black box marks the cell that holds the answer. Asked for the 1987 rent expense, the model answers 9,154 from the TailKeep cache, which is correct, and 120,000 from the End-Attention cache. This single page only illustrates the behaviour. Panel (c) reports exact match over all 583 questions of the 100 pages of our held-out evaluation against the eviction ratio, with the full cache at 90.22\%, and shows that the advantage of TailKeep grows as the budget shrinks.

We look at the problem through the geometry of the cached Value vectors. In language models, cached keys are known to be close to low-rank while values are not \citep{sun2025shadowkv}, and we observe the same asymmetry in a vision-language model, where the Value heads of a document page have several times the effective rank of the Key heads, that is, their energy is spread over several times more directions (\autoref{sec:experiments}). Read through the spectral view of SVD-inspired Attention \citep{arampatzakis2025svda, arampatzakis2026prescriptive}, this suggests a hypothesis for documents, namely that part of the fine-grained evidence lives in the weak directions of the Value spectrum, which we call the \emph{spectral tail}, and that a compressed cache should cover these directions rather than only the strongest ones.

\textbf{TailKeep} follows this principle. It is a training-free and query-agnostic method that scores each visual token by its Value energy across all layers and heads, sets aside the lowest-energy tokens, and then greedily selects the tokens whose last-layer Value descriptors are least explained by the tokens already kept, so that the retained set covers as much of the Value space as possible. Its selection criterion is a ridge-regularized log-determinant which, written in terms of the singular values of the selected descriptors, rewards energy added along weakly covered directions more than energy added along dominant ones, so it encourages spectral diversity without computing a decomposition. To make selection fast enough for prefill, a GPU implementation in Metal, Apple's GPU programming interface, which we call \texttt{Block-B16} after its block size, selects blocks of 16 tokens from a small candidate pool, approximating the sequential greedy rule.

Selecting diverse tokens is not new in itself. Diversity has been used to prune visual tokens before they enter the language model \citep{alvar2025divprune, zhang2025cdpruner} and to evict keys from a text cache without computing attention \citep{park2025keydiff}. \textit{What TailKeep adds is the object and the motivation of the selection.} It measures diversity on the cached Values, in their full descriptor dimension, with the aim of keeping the weak directions of the Value spectrum. Low-rank compression removes these directions by construction, and in our development diagnostics attention-based selection retained less of them than TailKeep. Overall, our contributions include:
\begin{itemize}
\item \textbf{A query-agnostic selector:} TailKeep combines Value-energy gating with greedy diversity selection on the full-dimensional last-layer Value descriptor, through a ridge-regularized log-determinant objective that has an exact reading in terms of the singular values of the selected descriptors, and its block-wise Metal implementation selects the tokens of a page in 41 to 125 ms.
\item \textbf{Spectral evidence:} in development experiments, restricting the selection descriptor to its leading directions lowers accuracy, and sequential TailKeep selection retains significantly more tail energy of the Value descriptor than End-Attention and Energy selection, an association that is consistent with the spectral-tail hypothesis.
\item \textbf{A held-out evaluation:} on 100 unseen DocVQA pages (583 questions), under an analysis plan fixed in advance and with document-clustered bootstrap and Holm-corrected sign-flip tests, TailKeep improves over end-of-image attention at 75\% and 85\% eviction and over energy-based and SnapKV-style selection at all three budgets, while keeping only 15\% of the visual key and value rows at the most aggressive budget.
\end{itemize}

%======================================================================
% 2. RELATED WORK
%======================================================================
\section{Related Work}
\label{sec:related}

% Query-aware KV-cache eviction
The most established approach to KV-cache compression is \textit{query-aware eviction}, which builds on the observation that attention is sparse, with a small set of tokens receiving most of it. H2O keeps these ``heavy-hitter'' tokens \citep{zhang2023h2o}, and StreamingLLM keeps the first few tokens, which act as attention sinks, together with a sliding window of recent ones \citep{xiao2024streamingllm}. SnapKV \citep{li2024snapkv} and PyramidKV \citep{cai2024pyramidkv} score tokens with attention pooled over an observation window at the end of the prompt, which usually contains the question. For vision-language models, FastV \citep{chen2024fastv} and VL-Cache \citep{tu2025vlcache} use the sparsity of cross-modal attention to prune visual tokens. All of these methods assume that the question is available when the cache is compressed, so a cache compressed for one question can lose the evidence that the next question needs.

% Query-agnostic KV-cache reuse
Closer to our setting is \textit{query-agnostic compression}, in which the cache is compressed once so that it can serve many later queries. KVzip \citep{kim2025kvzip} scores each token by how much it helps the model reconstruct the original context, and TaskPress \citep{park2026taskpress} guides compression with a task-level meta-query. Both were designed for text, and they either add forward passes to prefill or rely on prior knowledge of the task. For vision-language models, SparseVILA \citep{khaki2025sparsevila} prunes redundant visual tokens during prefill without looking at the query and retrieves query-relevant ones during decoding, and InfiniPot-V \citep{kim2025infinipotv} bounds the cache of streaming video by removing temporally redundant tokens and keeping those with the largest Value norms. TailKeep shares the query-agnostic setting and also scores tokens by Value energy, but uses this score only to gate and weight tokens before a diversity criterion. In our development experiments, ranking by Value energy alone performed clearly worse than adding the diversity step (\autoref{sec:experiments}). Like these methods, TailKeep works directly on the cache produced by image-only prefill, with no extra forward pass and no task prompt.

% Diversity-based token selection
A third line of work \textit{selects tokens by diversity} rather than by attention. Choosing a small, non-redundant subset is a classic problem, and submodular facility location and Determinantal Point Processes (DPPs) \citep{kulesza2012dpp} offer principled tools for it. Diversity has recently become a strong alternative to attention for pruning visual tokens. DivPrune \citep{alvar2025divprune} keeps the subset of visual tokens with the largest minimum pairwise distance, and CDPruner \citep{zhang2025cdpruner} selects tokens with a DPP conditioned on the instruction. For text KV caches, KeyDiff \citep{park2025keydiff} evicts the keys that are most similar to the rest, without computing attention. TailKeep uses a related log-determinant criterion but differs in what it is applied to and why. It operates on cached Value vectors rather than on input embeddings or keys, uses no instruction, and works in the full descriptor dimension, because it aims to retain the spectral tail rather than only to reduce redundancy.

% Spectral structure of attention and of the KV cache
Finally, our work relates to studies of the \textit{spectral structure of attention and of the KV cache}. Low-rank structure is widely used to compress the KV cache. ShadowKV \citep{sun2025shadowkv} observes that pre-RoPE keys are strongly low-rank while values are not, and accordingly stores the keys in low rank and offloads the values. SVD-inspired Attention (SVDA) \citep{arampatzakis2025svda} and its extensions to vision \citep{arampatzakis2026vit, arampatzakis2026depth, arampatzakis2026prescriptive} showed that separating the direction of attention from its spectral strength reveals how information is spread across attention eigenspaces. TailKeep is motivated by this spectral view, applied to the compression of a cache rather than to the design of attention, and does not implement an SVDA decomposition. It treats the high rank of the Values as a property to preserve, selects tokens with a standard log-determinant diversity objective that has a spectral reading, and analyses the result with spectral indicators such as the effective rank, which the SVDA studies also use.

%======================================================================
% 3. METHOD
%======================================================================
\section{TailKeep}
\label{sec:method}

% Problem setting
Consider a VLM that encodes a document image, such as a scanned or rendered page, into $N$ visual tokens during image-only prefill. For every decoder layer $\ell \in \{1, \dots, L\}$ and key-value head $h \in \{1, \dots, H\}$, the cache holds a key vector $\mathbf{K}_{\ell,h,i}$ and a Value vector $\mathbf{V}_{\ell,h,i}$ in $\mathbb{R}^{d_h}$ for each visual token $i$. The image is encoded once and then queried $M$ times, with questions $q_1, \dots, q_M$ that arrive only after compression. Given an eviction ratio $\rho \in (0, 1)$, the goal is to choose a set $\mathcal{S}$ of $k = \lceil (1 - \rho) N \rceil$ visual tokens whose keys and values are kept in every layer and head, without seeing any of the questions. All non-visual prefix tokens, such as the system prompt and the end-of-image token, are always kept and do not count toward $k$.

% Motivation: attention, energy and the spectral tail
Before describing the method, we explain why neither attention nor low-rank compression suits this setting. Query-aware methods rank visual tokens by the attention they receive from an observation window \citep{li2024snapkv, tu2025vlcache}. Without a text query, this window contains only image tokens, and the attention it produces may concentrate on a few structural anchors such as attention sinks \citep{xiao2024streamingllm}, leaving little budget for low-saliency patches that hold isolated digits or short strings.

A natural alternative is to compress the Values with a low-rank sketch. Spectral analyses of attention suggest why this is risky. SVD-inspired Attention (SVDA) \citep{arampatzakis2025svda, arampatzakis2026vit, arampatzakis2026depth} separates the direction of attention from its spectral strength and shows how information is spread across attention eigenspaces, and Prescriptive SVDA \citep{arampatzakis2026prescriptive} uses this spectrum to guide pruning. These works read the spectrum of a model in order to decide what can be removed. Applying the same lens to the cached Values of a document page points the other way. Consistent with earlier observations on language models \citep{sun2025shadowkv}, the Key heads of the model we study have low effective rank, whereas the Value heads have several times higher effective rank (\autoref{sec:experiments}). We therefore hypothesize that fine-grained evidence such as isolated numbers, dates and codes is partly carried by the smaller singular directions of the Value space, the \emph{spectral tail}, and that projecting onto a few leading directions can merge tokens that differ mainly along them. 

% TailKeep approach -- Value descriptor
TailKeep therefore keeps the full dimensionality and compresses along the other axis, selecting fewer tokens rather than fewer directions. The same spectral view also shapes how the tokens are chosen. Rather than computing a decomposition, TailKeep uses a selection objective that can be written as a function of the singular values of the selected descriptors. \textbf{TailKeep works in two stages}, a \textit{descriptor} for each visual token built from the cached Values, and a \textit{diversity selection} over these descriptors. \textbf{The descriptor} is built in three steps. First, each token receives a scalar score that pools its Value energy over all layers and heads (\textit{energy score}),
\begin{equation}
s_i = \frac{1}{LH} \sum_{\ell=1}^{L} \sum_{h=1}^{H} \frac{\|\mathbf{V}_{\ell,h,i}\|_2^2}{\frac{1}{N}\sum_{j=1}^{N} \|\mathbf{V}_{\ell,h,j}\|_2^2}
\label{eq:energy}
\end{equation}
so that every layer and head contributes on the same scale. Tokens whose score falls below the 10th percentile $\tau$ of the page are excluded from selection through the gate $\gamma_i$, which equals one when $s_i \ge \tau$ and $s_i > 0$ and zero otherwise. The gate is an energy heuristic that sets aside the weakest tokens of the page, and it does not identify text or background explicitly. Second, \textbf{the direction} of each token is taken from the last decoder layer, where the $H$ Value heads are rescaled to unit root-mean-square over the page and concatenated,
\begin{equation}
\mathbf{y}_i = \left[ \frac{\mathbf{V}_{L,1,i}}{a_1}, \dots, \frac{\mathbf{V}_{L,H,i}}{a_H} \right] \in \mathbb{R}^{D}
\label{eq:direction}
\end{equation}
with $D = H d_h$ and head scales
\begin{equation}
a_h = \sqrt{\frac{1}{N} \sum_{j=1}^{N} \|\mathbf{V}_{L,h,j}\|_2^2}
\label{eq:headscale}
\end{equation} The rescaling balances the heads without normalizing individual tokens, so each token keeps its own magnitude. Finally, the direction is weighted by the gated energy and the page is brought to a common scale (descriptor),
\begin{equation}
\mathbf{f}_i = \sqrt{\frac{\gamma_i s_i}{c}}\mathbf{y}_i
\label{eq:descriptor}
\end{equation}
where the page constant $c$
\begin{equation}
c = \frac{\sum_{j=1}^{N} \gamma_j s_j \|\mathbf{y}_j\|_2^2}{\sum_{j=1}^{N} \gamma_j}
\label{eq:pagescale}
\end{equation}
is chosen so that the eligible descriptors have unit mean squared norm. All denominators in \eqref{eq:energy}--\eqref{eq:pagescale} are bounded below by small numerical floors. The vector $\mathbf{f}_i$ of \eqref{eq:descriptor} is the descriptor of token $i$ used in the rest of the method.

% Diversity selection
With the descriptors in place, the second stage selects the tokens. Let $\mathbf{F} \in \mathbb{R}^{N \times D}$ have rows $\mathbf{f}_i$ and let $\mathbf{G} = \mathbf{F}\mathbf{F}^\top$. TailKeep selects eligible tokens greedily, one at a time, each time adding the token that increases the diversity objective defined below the most and never revisiting earlier choices. With $\mathcal{S}$ the tokens selected so far, the next token is the eligible token outside $\mathcal{S}$ with the largest ridge-regularized residual energy
\begin{equation}
e_i(\mathcal{S}) = G_{ii} - \mathbf{G}_{i\mathcal{S}} \left( \mathbf{G}_{\mathcal{S}\mathcal{S}} + \delta \mathbf{I} \right)^{-1} \mathbf{G}_{\mathcal{S}i}
\label{eq:greedy}
\end{equation}
with $\delta = 1$, which equals the mean squared norm of the eligible descriptors after the scaling of \eqref{eq:descriptor}, so the ridge is on the scale of a typical descriptor of the page. The residual measures how much of a token's descriptor is not explained by the tokens already kept. Since 
\begin{equation}
\det(\mathbf{I} + \mathbf{G}_{\mathcal{S}'\mathcal{S}'}) = \det(\mathbf{I} + \mathbf{G}_{\mathcal{S}\mathcal{S}}) \, (1 + e_i(\mathcal{S}))
\end{equation}
for $\mathcal{S}' = \mathcal{S} \cup \{i\}$, each step greedily maximizes the ridge-regularized log-determinant diversity objective 
\begin{equation}
\Phi(\mathcal{S}) = \log\det(\mathbf{I} + \mathbf{G}_{\mathcal{S}\mathcal{S}})
\end{equation}
As $\mathbf{I} + \mathbf{G}_{\mathcal{S}\mathcal{S}}$ is a principal submatrix of $\mathbf{I} + \mathbf{G}$, maximizing $\Phi$ over sets of size $k$ amounts to finding the most probable subset, the MAP subset, of a determinantal point process restricted to $k$ items whose probabilities are proportional to $\det(\mathbf{I} + \mathbf{G}_{\mathcal{S}\mathcal{S}})$ \citep{kulesza2012dpp}. Finding this subset exactly is intractable for thousands of tokens, so TailKeep uses the greedy rule, which approximates it and, because its selection order is fixed, also yields nested subsets for all budgets in a single pass. Put simply, a token is chosen when it points in a direction that the current selection does not yet cover, and the energy weighting favours the stronger tokens along each direction.

The objective has a direct spectral reading. Let $\mathbf{F}_{\mathcal{S}}$ stack the descriptors of the selected tokens and let $\sigma_u(\mathbf{F}_{\mathcal{S}})$, $u = 1, \dots, D$, be its singular values. Since $\mathbf{G}_{\mathcal{S}\mathcal{S}} = \mathbf{F}_{\mathcal{S}}\mathbf{F}_{\mathcal{S}}^\top$, Sylvester's determinant identity gives $\det(\mathbf{I} + \mathbf{F}_{\mathcal{S}}\mathbf{F}_{\mathcal{S}}^\top) = \det(\mathbf{I} + \mathbf{F}_{\mathcal{S}}^\top\mathbf{F}_{\mathcal{S}})$, and because the eigenvalues of $\mathbf{F}_{\mathcal{S}}^\top\mathbf{F}_{\mathcal{S}}$ are the squared singular values $\sigma_u^2(\mathbf{F}_{\mathcal{S}})$, we obtain
\begin{equation}
\log\det\left(\mathbf{I} + \mathbf{G}_{\mathcal{S}\mathcal{S}}\right) = \sum_{u=1}^{D} \log\left(1 + \sigma_u^2(\mathbf{F}_{\mathcal{S}})\right)
\label{eq:spectral}
\end{equation}
so the objective is a function of the spectrum of the selected descriptors, although this spectrum is never computed. The identity concerns the weighted and scaled descriptors of \eqref{eq:descriptor}, not the raw Values of each layer and head. Each term is concave in the spectral energy $\sigma_u^2$, so an equal increase of energy raises the objective more along a weak direction of $\mathbf{F}_{\mathcal{S}}$ than along a dominant one. The criterion therefore encourages spectral diversity in the selected descriptors, favouring selections that strengthen their weak directions, the spectral tail, over selections that further reinforce the strongest ones. \textit{This is the sense in which we call TailKeep a spectral-tail selector, and the reading is in line with the view of SVD-inspired Attention that the way energy is distributed across singular directions, and not only its total, carries information} \citep{arampatzakis2025svda, arampatzakis2026vit}. The same set $\mathcal{S}$ is applied to the keys and values of every layer and head, and the retained tokens keep their original positions.

% Block-wise selection on the GPU
The greedy rule is simple but sequential. Applying \eqref{eq:greedy} one token at a time requires $k$ dependent steps, which is slow on a GPU. \texttt{Block-B16} (\autoref{alg:tailkeep}) replaces it with a \textit{block-wise approximation}. It maintains the conditional Gram matrix $\mathbf{Z}$, initialized to $\mathbf{G}$, whose diagonal holds the current residuals $e_i(\mathcal{S})$. Each block selects $b \le B = 16$ tokens. A pool $\mathcal{P}$ of the eligible unselected tokens with the largest residuals is extracted first, with $|\mathcal{P}| = 4b$ or fewer if fewer tokens remain. A fused Metal kernel then selects the $b$ tokens one by one inside the pool, and after each selected token $p$ it updates a local copy $\mathbf{Z}^{\mathcal{P}}$ of the pool entries,
\begin{equation}
Z^{\mathcal{P}}_{ij} \leftarrow Z^{\mathcal{P}}_{ij} - \frac{Z^{\mathcal{P}}_{ip} \, Z^{\mathcal{P}}_{jp}}{1 + \max\{Z^{\mathcal{P}}_{pp}, 0\}}
\label{eq:pivot}
\end{equation}
which is the one-step form of \eqref{eq:greedy} restricted to the pool, with the maximum guarding against small negative residuals caused by rounding. Once the block $\mathcal{B}$ is chosen, the full matrix is updated at once,
\begin{equation}
\mathbf{Z} \leftarrow \mathbf{Z} - \mathbf{Z}_{\mathcal{T}\mathcal{B}} \left( \mathbf{Z}_{\mathcal{B}\mathcal{B}} + \mathbf{I} \right)^{-1} \mathbf{Z}_{\mathcal{B}\mathcal{T}}
\label{eq:block}
\end{equation}
where $\mathcal{T} = \{1, \dots, N\}$ indexes all visual tokens, so that $\mathbf{Z}_{\mathcal{T}\mathcal{B}}$ and $\mathbf{Z}_{\mathcal{B}\mathcal{T}}$ are the columns and the rows of $\mathbf{Z}$ indexed by $\mathcal{B}$. The update uses a Cholesky factorization of the $b \times b$ matrix $\mathbf{Z}_{\mathcal{B}\mathcal{B}} + \mathbf{I}$ and a triangular system solution. Inside the pool the selection follows the sequential rule, but tokens outside the pool cannot be chosen before the next block, so \texttt{Block-B16} approximates the sequential procedure rather than reproducing it. Selection pauses at each budget of interest, shortening the block when needed, so the subsets for all eviction ratios are nested and come from a single pass.

\begin{algorithm}[t]
\caption{TailKeep (\texttt{Block-B16}).}
\label{alg:tailkeep}
\begin{algorithmic}[1]
\REQUIRE Descriptors $\mathbf{F}$, gates $\gamma$, budgets $k_1 < \dots < k_J$, block size $B = 16$
\ENSURE Nested token sets $\mathcal{S}_1 \subset \dots \subset \mathcal{S}_J$ with $|\mathcal{S}_j| = k_j$
\STATE $\mathbf{Z} \leftarrow \mathbf{F}\mathbf{F}^\top$, \quad $\mathcal{S} \leftarrow \emptyset$, \quad $j \leftarrow 1$
\WHILE{$j \le J$}
    \STATE $b \leftarrow \min(B, k_j - |\mathcal{S}|)$
    \STATE $\mathcal{P} \leftarrow$ up to $4b$ eligible tokens $i \notin \mathcal{S}$ with the largest $Z_{ii}$
    \STATE $\mathcal{B} \leftarrow \emptyset$, \quad $\mathbf{Z}^{\mathcal{P}} \leftarrow \mathbf{Z}_{\mathcal{P}\mathcal{P}}$
    \FOR{$t = 1$ \TO $b$}
        \STATE $p \leftarrow$ the token of $\mathcal{P} \setminus \mathcal{B}$ with the largest $Z^{\mathcal{P}}_{pp}$, ties to the lower index
        \STATE $\mathcal{B} \leftarrow \mathcal{B} \cup \{p\}$ and update $\mathbf{Z}^{\mathcal{P}}$ by Eq.~\eqref{eq:pivot}
    \ENDFOR
    \STATE Update $\mathbf{Z}$ by Eq.~\eqref{eq:block} and symmetrize it
    \STATE $\mathcal{S} \leftarrow \mathcal{S} \cup \mathcal{B}$
    \IF{$|\mathcal{S}| = k_j$}
        \STATE $\mathcal{S}_j \leftarrow \mathcal{S}$, \quad $j \leftarrow j + 1$
    \ENDIF
\ENDWHILE
\RETURN $\mathcal{S}_1, \dots, \mathcal{S}_J$
\end{algorithmic}
\end{algorithm}

%======================================================================
% 4. EXPERIMENTS
%======================================================================
\section{Experiments}
\label{sec:experiments}

% Setup: model and data
We first describe the model, the data and the evaluation protocol, and then report the main results, the cost of selection, the ablations and the spectral diagnostics. We use Qwen2.5-VL-7B-Instruct \citep{bai2025qwen25vl} with $L = 28$ decoder layers and $H = 4$ key-value heads of dimension $d_h = 128$, so that $D = 512$. Images keep their aspect ratio with at most $3072 \times 28 \times 28$ pixels, which gives between 1,665 and 3,055 visual tokens per page (mean 2,978). We evaluate on the validation split of DocVQA \citep{mathew2021docvqa}. Inference runs in float32 with eager attention through PyTorch on a Mac Studio with an Apple M1 Ultra and 128\,GB of unified memory, and the selection kernels are written in Metal.

% Protocol
Development and evaluation used separate sets of pages. Method development used a development set of 25 pages (139 questions), while the evaluation uses a held-out evaluation set of 100 other pages, one per source document, with 583 questions in total. A page enters the evaluation set if it has at least two questions and more than 1,500 visual tokens and shares no source, question or duplicate image with the development material. Pages are ordered by their number of questions with a seeded tie-break, so the evaluation set is a question-rich subset of the validation split rather than a random sample. The evaluation set, methods, budgets, metrics and statistical analysis were fixed before the evaluation in a timestamped record, hash-linked to the code and data.

% Evaluation
The evaluation follows the setting of \autoref{sec:method}. Each page is prefilled once with the image alone. Every method then selects the visual tokens to keep at 50\%, 75\% and 85\% eviction, and all questions of the page are answered from the same compressed cache with greedy decoding of up to 64 tokens. We report exact match (EM) and the Average Normalized Levenshtein Similarity (ANLS) \citep{mathew2021docvqa}, after lowercasing and trimming the answers, on all 583 questions. The uncompressed model reaches 90.22\% EM and 0.9418 ANLS.

% Baselines
We compare TailKeep with three query-agnostic baselines, and all methods keep exactly the same number of visual tokens and therefore the same cache size. \emph{End-Attention} ranks visual tokens by the attention they receive from the end-of-image token, averaged over heads and layers. \emph{Energy} ranks them by their normalized Key and Value energy, averaged over heads and layers. \emph{SnapKV-style} is an image-only adaptation of SnapKV \citep{li2024snapkv}. It uses the last 64 positions of the image prefix as the observation window, scores each visual token by the attention it receives from this window, smooths the scores with average pooling of width 5, and always keeps the visual tokens that lie inside the window, counting them toward the same budget. None of the methods sees a question.

% Statistics
The statistical analysis follows this record. The primary analysis compares TailKeep with each baseline at each budget on EM and ANLS, a family of 18 tests. Differences are averaged over questions, 95\% confidence intervals come from 10,000 bootstrap resamples of whole documents, and p-values come from 100,000 paired sign flips at the document level and are adjusted with the Holm procedure.

% Main results
Turning to the results, \autoref{tab:main} reports accuracy on all 583 questions. At 50\% eviction, TailKeep keeps most of the full-cache accuracy, with 83.02\% EM against 90.22\% for the full cache. As the budget shrinks, its margin over the baselines widens. At 85\% eviction, with 15\% of the visual tokens kept, TailKeep reaches 50.60\% EM and 0.6802 ANLS, against 38.25\% and 0.4934 for End-Attention, the strongest baseline, and about 30\% EM for Energy and SnapKV-style.

\begin{table}[t]
\centering
\small
\setlength{\tabcolsep}{4pt}
\begin{tabular}{lccc}
\toprule
Method & 50\% & 75\% & 85\% \\
\midrule
Full cache & \multicolumn{3}{c}{90.22 / .9418} \\
\midrule
End-Attention & 81.82 / .8842 & 59.01 / .6874 & 38.25 / .4934 \\
Energy & 71.36 / .7945 & 44.94 / .5610 & 29.16 / .4086 \\
SnapKV-style & 73.93 / .8078 & 50.09 / .5925 & 30.19 / .3949 \\
TailKeep & \textbf{83.02} / \textbf{.9072} & \textbf{67.75} / \textbf{.8118} & \textbf{50.60} / \textbf{.6802} \\
\bottomrule
\end{tabular}
\caption{EM (\%) / ANLS at three eviction ratios.}
\label{tab:main}
\end{table}

\autoref{tab:delta} gives the paired differences against End-Attention. At 75\% and 85\% eviction, TailKeep improves EM by 8.75 and 12.35 percentage points and ANLS by 0.1245 and 0.1867, and all four differences are significant after Holm correction (largest adjusted $p = 0.021$). At 50\% eviction, TailKeep is ahead by 1.20 points of EM, but the confidence interval includes zero and the difference is not significant. Against Energy and SnapKV-style, all 12 comparisons are significant, with EM gains between 9.09 and 22.81 points and adjusted $p \le 0.00052$. As a secondary analysis, we also averaged the differences per document. The question-level EM difference against End-Attention at 75\% remains significant when the correction covers both kinds of estimate ($p = 0.043$), although the document-averaged EM difference at that budget is not ($p = 0.23$).

\begin{table}[t]
\centering
\footnotesize
\setlength{\tabcolsep}{3pt}
\begin{tabular}{lcccc}
\toprule
Eviction & $\Delta$EM & 95\% CI & $\Delta$ANLS & 95\% CI \\
\midrule
50\% & +1.20 & [$-$2.85, +5.60] & +.0230 & [$-$.0112, +.0646] \\
75\% & +8.75 & [+2.81, +14.69] & +.1245 & [+.0712, +.1801] \\
85\% & +12.35 & [+7.25, +17.38] & +.1867 & [+.1375, +.2371] \\
\bottomrule
\end{tabular}
\caption{TailKeep minus End-Attention.}
\label{tab:delta}
\end{table}

% Selection cost
Because TailKeep runs during prefill, its cost also matters. Selection takes a median of 124.7, 65.0 and 40.6\,ms per page at 50\%, 75\% and 85\% eviction, measured as the median of three warm runs after a cold run, with GPU synchronization. The time covers the descriptors, the Gram matrix and all selection steps, and excludes prefill, cache compaction and decoding. For reference, the shared float32 image prefill of the same pages, which also extracted the attention used by the two attention-based baselines, took a median of 13.9\,s in our setup, so selection adds about 1\% to it. Selection becomes faster under stronger eviction because fewer tokens have to be selected. The baselines select faster, in 5 to 28 ms, but their times exclude the extraction of attention weights during prefill, which the two attention-based baselines require and TailKeep does not.

% Ablations
To see which parts of TailKeep matter, \autoref{tab:ablation} reports variants of the method on the development set, where all variants use sequential selection. Removing the diversity step and keeping the tokens with the highest energy score $s_i$ costs 20.14 points of EM at 75\% and 16.55 points at 85\% eviction (Holm-adjusted $p = 0.025$ and $0.011$ over the 18 development tests). TailKeep was developed from an earlier variant that reweights the descriptor along its singular directions before selection, partially flattening its spectrum. On this set the explicit reweighting gave lower EM than the plain descriptor at 50\% and 75\% eviction and equal EM at 85\%. One possible interpretation, suggested by \eqref{eq:spectral} but not tested, is that the log-determinant already rewards the weak directions. The final method uses the plain descriptor of \eqref{eq:descriptor}. Removing the whole magnitude channel from the reweighted variant, that is the energy weighting, the gate and the norm of each token, gives the lowest accuracy at every budget. Projecting the descriptor onto its leading $r$ directions before selection lowers accuracy at every budget, more for $r = 16$ than for $r = 32$. This projection changes only the selection descriptor, and the retained cache stays full-dimensional. Finally, \texttt{Block-B16} matched the aggregate EM and ANLS of sequential selection at all three budgets on this set, and blocks of 32 and 64 tokens gave similar results.

\begin{table}[t]
\centering
\footnotesize
\setlength{\tabcolsep}{3pt}
\begin{tabular}{lccc}
\toprule
Variant & 50\% & 75\% & 85\% \\
\midrule
Energy only & 76.26 / .8692 & 45.32 / .5578 & 25.18 / .3275 \\
No magnitude channel & 57.55 / .7220 & 29.50 / .4343 & 16.55 / .2745 \\
Spectral reweighting & 81.29 / .8859 & 57.55 / .6955 & 41.73 / .5448 \\
Rank 32 & 71.94 / .8382 & 46.04 / .6166 & 32.37 / .4573 \\
Rank 16 & 64.03 / .7858 & 35.97 / .5278 & 23.74 / .3703 \\
\midrule
TailKeep (sequential) & 84.17 / .9061 & 65.47 / .7664 & 41.73 / .5526 \\
TailKeep (\texttt{Block-B16}) & 84.17 / .9061 & 65.47 / .7664 & 41.73 / .5526 \\
\bottomrule
\end{tabular}
\caption{Ablations, EM (\%) / ANLS, development set.}
\label{tab:ablation}
\end{table}

% Spectral diagnostics
Finally, to relate the selection to the spectrum of the cache, we measured on the development set the spectrum of the retained rows of three matrices, namely the direction $\mathbf{y}_i$ of \eqref{eq:direction}, which is the last-layer descriptor without energy weighting, and the raw Keys and Values of every head and layer. For each we report the effective rank, a spectral indicator also used in the SVDA studies \citep{arampatzakis2026vit}, defined as the exponential of the entropy of the normalized squared singular values, together with the tail mass, the share of spectral energy beyond the 32 largest directions. These diagnostics use the subsets of sequential TailKeep selection.

Two observations stand out. First, Keys and Values differ sharply. For the tokens kept by TailKeep at 50\% eviction, the Key heads have a mean effective rank of 11.5 out of 128, against 59.6 for the Value heads. Second, TailKeep retains significantly more of the Value spectrum than End-Attention and Energy at every budget. At 85\% eviction, compared with End-Attention, the effective rank of the retained directions $\mathbf{y}_i$ is higher by 23.4 (95\% CI [20.9, 26.0]) and its tail mass by 0.108 ([0.096, 0.120]), and the differences with Energy are larger still. All 36 effective-rank and tail-mass comparisons are significant after Holm correction over the 72 diagnostic tests (adjusted $p \le 0.0023$). These results show an association between the selection of TailKeep and a broader retained Value spectrum, which is consistent with the spectral form of its objective in \eqref{eq:spectral} and with the spectral-tail hypothesis, but they do not by themselves show that answer-bearing details reside in the tail.

%======================================================================
% 5. DISCUSSION
%======================================================================
\section{Discussion}
\label{sec:discussion}

The results support a simple picture of query-agnostic compression on document pages. When the budget is generous, keeping the tokens that the end-of-image token attends to is almost as good as TailKeep, and the two cannot be separated statistically at 50\% eviction. As the budget shrinks, attention-based and energy-based selection lose accuracy much faster, while TailKeep keeps a set of tokens that is both energetic and diverse in the Value space, and in the development diagnostics its sequential form retained a broader part of the descriptor spectrum. The ablations suggest that both ingredients are needed, since energy alone keeps redundant tokens and diversity without the energy weighting keeps weak ones.

More broadly, the results are in line with a point made by SVD-inspired Attention, that the way energy is spread across singular directions matters, and not only how much energy there is. SVDA used this view to design attention, and it motivated TailKeep, which decides what to keep in the cache of an already trained model through an objective that is concave in the spectral energies of the selected descriptors.

Several limitations qualify these conclusions. \texttt{Block-B16} restricts each block to a small candidate pool and has no guarantee of selecting the same tokens as sequential greedy selection. On the development set it matched the aggregate accuracy of sequential selection, but the agreement of the selected tokens and of individual predictions was not verified. The evaluation covers one model, one dataset and a question-rich subset of the DocVQA validation split, so the conclusions are limited to this setting. The implementation runs in float32 on Apple silicon with Metal kernels, and the reported times cover selection only, without cache compaction, decoding or a measured multi-turn serving system. The memory saving refers to the visual key and value rows, since non-visual prefix rows remain and selection itself needs working memory, and we did not measure end-to-end serving speed, peak memory or the benefit of a persistent multi-turn deployment. The SnapKV-style baseline is an image-only adaptation rather than a reproduction of SnapKV, and a direct empirical comparison with diversity-based selection on visual embeddings \citep{alvar2025divprune, zhang2025cdpruner} or on cached keys \citep{park2025keydiff} would complement the comparisons reported here. The spectral identity of \eqref{eq:spectral} concerns the selection descriptors, so it does not guarantee that the spectrum of the full cache is preserved. The spectral diagnostics come from the development set with sequential selection and show an association rather than a causal mechanism, and they do not show that answer-bearing details lie in tail directions. Finally, the gate percentile, the pool size and the ridge were fixed during development and not tuned systematically.

%======================================================================
% 6. CONCLUSION
%======================================================================
\section{Conclusion}
\label{sec:conclusion}

TailKeep compresses the visual KV cache of a document page before any question is known, by keeping tokens that are both energetic and diverse in the Value space. Its criterion can be written in terms of the singular values of the selected Value descriptors and favours their weak directions, a choice motivated by the spectral view of SVD-inspired Attention. On a held-out set of DocVQA pages, evaluated under an analysis plan fixed in advance, it preserved clearly more accuracy than attention-based and energy-based selection at 75\% and 85\% eviction, and development diagnostics associate this with retaining more of the Value spectrum. Testing the spectral-tail hypothesis causally, and extending the evaluation to other models, datasets and hardware, are the natural next steps.

%======================================================================
% REFERENCES
%======================================================================
{
\small
\bibliographystyle{ieeenat_fullname}
\bibliography{references}
}

%======================================================================
% APPENDIX
%======================================================================
\twocolumn[{%

\centering
\footnotesize
\setlength{\tabcolsep}{5pt}
\begin{tabular}{llcccccc}
\toprule
Baseline & Eviction & $\Delta$EM (points) & 95\% CI & $p_{\text{Holm}}$ & $\Delta$ANLS & 95\% CI & $p_{\text{Holm}}$ \\
\midrule
End-Attention & 50\% & +1.20 & [$-$2.85, +5.60] & 0.64 & +.0230 & [$-$.0112, +.0646] & 0.52 \\
End-Attention & 75\% & +8.75 & [+2.81, +14.69] & 0.021 & +.1245 & [+.0712, +.1801] & 0.0002 \\
End-Attention & 85\% & +12.35 & [+7.25, +17.38] & 0.0002 & +.1867 & [+.1375, +.2371] & 0.0002 \\
Energy & 50\% & +11.66 & [+6.94, +16.46] & 0.0002 & +.1127 & [+.0726, +.1549] & 0.0002 \\
Energy & 75\% & +22.81 & [+17.15, +28.62] & 0.0002 & +.2509 & [+.1975, +.3052] & 0.0002 \\
Energy & 85\% & +21.44 & [+16.14, +26.81] & 0.0002 & +.2715 & [+.2211, +.3233] & 0.0002 \\
SnapKV-style & 50\% & +9.09 & [+4.75, +13.60] & 0.0005 & +.0994 & [+.0593, +.1415] & 0.0002 \\
SnapKV-style & 75\% & +17.67 & [+11.74, +23.62] & 0.0002 & +.2194 & [+.1644, +.2746] & 0.0002 \\
SnapKV-style & 85\% & +20.41 & [+15.37, +25.49] & 0.0002 & +.2853 & [+.2334, +.3369] & 0.0002 \\
\bottomrule
\end{tabular}
\captionof{table}{TailKeep minus each baseline, all primary comparisons.}
\label{tab:allstats}
\vspace{1.5em}
}]
\appendix

\section{Supplementary details and results}
\label{app:supp}
This appendix gives the complete primary analysis, the full settings of the method and of the evaluation, the results on the questions that the full model answers correctly, the effect of the block size and the complete spectral diagnostics.

% Complete primary analysis
The primary analysis of \autoref{sec:experiments} is given in full in \autoref{tab:allstats}, which lists all 18 comparisons. Each difference is the question-level mean over the 583 questions, with a 95\% percentile interval from 10,000 bootstrap resamples of whole documents and a two-sided p-value from 100,000 paired sign flips at the document level, with one sign shared by all questions of a document and the add-one correction, adjusted with the Holm procedure over the 18 tests. The intervals are pointwise and not simultaneous.

% Implementation details
\autoref{tab:settings} lists the settings of TailKeep and of the evaluation. All of them were fixed during development, on the separate development set of 25 pages, and kept unchanged for the evaluation. The energy score of \eqref{eq:energy} pools all 28 layers and the 4 key-value heads of every layer, while the descriptor of \eqref{eq:direction} uses only the Values of the last layer. The numerical floors are $10^{-30}$ for the energy normalization and $10^{-12}$ for the head and page scales, and selection runs in float32 on the GPU.
% Questions answered correctly by the full model
As a descriptive complement to the primary analysis, \autoref{tab:nativecorrect} restricts the results to the 526 of the 583 questions that the uncompressed model answers exactly, and shows the same ordering of the methods.

% Block size
The block size of \texttt{Block-B16} has little effect on accuracy. On the development set, blocks of 16, 32 and 64 tokens give almost the same accuracy as sequential selection (\autoref{tab:blocksize}). Larger blocks need fewer steps but choose more tokens from each pool before the residuals are refreshed, and their accuracy moves by less than two points of EM in either direction. We use $B = 16$ throughout.

% Spectral diagnostics in full
Finally, \autoref{tab:spectral} gives the differences in effective rank and tail mass of the retained directions $\mathbf{y}_i$ between sequential TailKeep and each of End-Attention and Energy, on the 25 development pages. Intervals come from 10,000 bootstrap resamples of documents, and all differences are significant after Holm correction over the 72 diagnostic tests. The difference grows as the budget shrinks, in line with the accuracy results.

\begin{table}[t]
\centering
\footnotesize
\setlength{\tabcolsep}{4pt}
\begin{tabular}{ll}
\toprule
Setting & Value \\
\midrule
Energy gate & 10th percentile of $s_i$ on the page \\
Descriptor & last layer, $H = 4$ heads, $D = 512$ \\
Ridge $\delta$ & 1 \\
Block size $B$ & 16 \\
Candidate pool & $4b$ tokens \\
Image size & at most $3072 \times 28 \times 28$ pixels \\
Decoding & greedy, at most 64 new tokens \\
Precision & float32, eager attention \\
Statistics seed & 20261211 \\
\bottomrule
\end{tabular}
\caption{Settings.}
\label{tab:settings}

\vspace{1.2em}
\footnotesize
\setlength{\tabcolsep}{3pt}
\begin{tabular}{lccc}
\toprule
Method & 50\% & 75\% & 85\% \\
\midrule
End-Attention & 89.92 / .9308 & 64.26 / .7214 & 42.02 / .5184 \\
Energy & 77.57 / .8375 & 48.86 / .5916 & 31.75 / .4336 \\
SnapKV-style & 80.99 / .8495 & 54.18 / .6154 & 32.70 / .4107 \\
TailKeep & 91.25 / .9602 & 73.38 / .8516 & 55.51 / .7146 \\
\bottomrule
\end{tabular}
\caption{EM (\%) / ANLS on the 526 questions answered by the full model.}
\label{tab:nativecorrect}

\vspace{1.2em}
\footnotesize
\setlength{\tabcolsep}{3pt}
\begin{tabular}{lccc}
\toprule
Selection & 50\% & 75\% & 85\% \\
\midrule
Sequential & 84.17 / .9061 & 65.47 / .7664 & 41.73 / .5526 \\
$B = 16$ & 84.17 / .9061 & 65.47 / .7664 & 41.73 / .5526 \\
$B = 32$ & 84.17 / .9061 & 64.75 / .7592 & 42.45 / .5594 \\
$B = 64$ & 84.17 / .9061 & 65.47 / .7666 & 43.17 / .5661 \\
\bottomrule
\end{tabular}
\caption{Block size, EM (\%) / ANLS, development set.}
\label{tab:blocksize}

\vspace{1.2em}
\footnotesize
\setlength{\tabcolsep}{3pt}
\begin{tabular}{llcc}
\toprule
Baseline & Eviction & $\Delta$ effective rank & $\Delta$ tail mass \\
\midrule
End-Attention & 50\% & +6.63 [5.01, 8.06] & +.030 [.022, .036] \\
End-Attention & 75\% & +16.87 [14.85, 18.89] & +.077 [.067, .086] \\
End-Attention & 85\% & +23.45 [20.89, 26.05] & +.108 [.096, .120] \\
Energy & 50\% & +11.30 [9.68, 13.25] & +.050 [.043, .059] \\
Energy & 75\% & +22.54 [20.04, 25.38] & +.106 [.095, .120] \\
Energy & 85\% & +28.26 [25.48, 31.27] & +.139 [.125, .153] \\
\bottomrule
\end{tabular}
\caption{Retained Value spectrum, TailKeep minus baseline.}
\label{tab:spectral}
\end{table}

\end{document}